\documentclass[letterpaper,10pt]{ditect}

\newif\ifivreview
\ivreviewfalse
\ifivreview
    \ditectnologo  
    \ditectnolabel
\fi

\usepackage{bm}
\usepackage{booktabs}
\usepackage{cite}
\usepackage[hyphens]{url}
\usepackage{hyperref}            

\theoremstyle{ditect}

\ditectbox{defn}
\ditectbox{theorem}
\ditectbox{prop}

\theoremstyle{remark}

\newcommand{\sd}[1]{\textcolor{magenta}{[Sharon: #1]}}

\allowdisplaybreaks

\usepackage{comment}
\usepackage[normalem]{ulem}
\title{SIS-NODE: A Physics-Informed Graph Neural ODE for Spatiotemporal Traffic Propagation}
\shorttitle{SIS-NODE}            

\ifivreview
    \author{Anonymous Authors}
    \hypersetup{pdfauthor={}}
\else
    \author{Zhiqi Qi\textsuperscript{1} and Xuan Di\textsuperscript{1,2}}
    \affiliation{%
        \textsuperscript{1}Department of Civil Engineering and Engineering Mechanics, Columbia University\\
        \textsuperscript{2}Data Science Institute, Columbia University}
    \correspondence{sharon.di@columbia.edu}
    \hypersetup{pdfauthor={Zhiqi Qi; Xuan Di}}
\fi
\hypersetup{
    pdftitle={SIS-NODE: A Physics-Informed Graph Neural ODE for Spatiotemporal Traffic Propagation},
    pdfkeywords={SIS-NODE, Networked SIS, Spatiotemporal traffic propagation, Physics-informed learning, Graph neural ordinary differential equations}
}

\begin{document}

\begin{abstract}
Understanding how traffic congestion propagates across road networks is crucial for urban traffic operation and management. 
This paper proposes SIS-NODE, a physics-informed graph neural ordinary differential equation (ODE) framework for spatiotemporal traffic propagation guided by SISneT. First, we adapt the networked Susceptible-Infected-Susceptible (SIS) model to traffic (SISneT), a road-segment level ordinary differential equation (ODE) system. Next, a graph neural ODE learns the macroscopic density dynamics from observed trajectories under the guidance of SISneT through physics-informed losses from link-level flow conservation. 
Experiments using real world data from a highway stretch (NGSIM US-101) and an urban street grid (pNEUMA, Athens) demonstrate that SIS-NODE outperforms physical traffic models and physics-informed neural ODE baselines across short- and long-term traffic prediction tasks.
\end{abstract}

\maketitle


\section{Introduction}

Understanding how traffic congestion propagates on road networks is crucial for city operation and management. Recent studies have used epidemic models for this problem. Most are population level models such as the Susceptible-Infected-Recovered (SIR) model, in which congestion spreads across a city at a rate analogous to the infection rate of a disease\cite{wu2004simulation,learning_traffic_sis,Saberi_2020,chen_quasi_contagion}. 
These models, however, describe a city by the average density over all of its road segments. That aggregation captures overall traffic conditions but is too coarse for real time operation and control, such as signal control at individual intersections. Susceptible-Infected-Susceptible (SIS) models on networks\cite{mei_epidemics_source,punzo_flow} has broadened the capacity of epidemiology models, by generalizing the ``basic reproduction number" on a population level to the network dimension, which further helps model how traffic congestion propagates along individual edges and across junction points at finer granularity.

\begin{figure*}[!t]
    \centering
    \includegraphics[width=\textwidth]{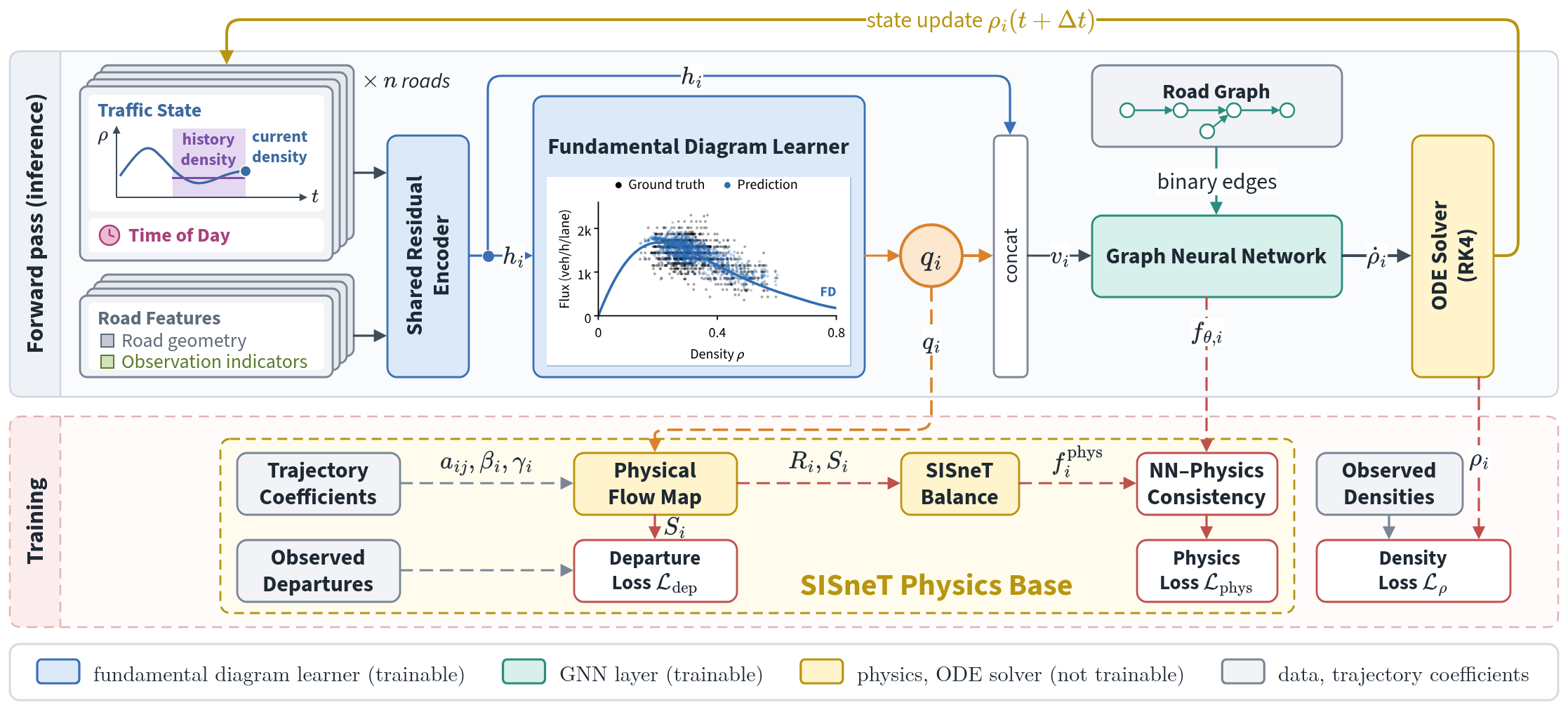}
    \caption{Architecture of the proposed SIS-NODE framework. Top (inference): a feature encoder and a FDL predict each road's traffic flux $q_i$, which is concatenated with the latent state $h_i$ and passed to a graph neural ODE to predict density trajectories. Bottom (training): the shared traffic flux $q_i$ enters the SISneT physical model to compute the sending flow loss and the physics-informed loss.}
    \label{fig:model_pipeline}
\end{figure*}

This paper proposes SIS-NODE (see Figure~\ref{fig:model_pipeline}), a physics-informed graph neural ordinary differential equation (ODE) framework for spatiotemporal traffic propagation. The neural ODE is trained under the guidance of SISneT. We first adapt the networked Susceptible-Infected-Susceptible (SIS) model to traffic (SISneT), a road-segment level ordinary differential equation (ODE) system. A graph neural ODE then learns the density dynamics from observed trajectories. SISneT enters training through physics-informed losses that penalize deviations from flow conservation in the learned dynamics. The resulting model gives a fine-grained, continuous-time representation of macroscopic traffic dynamics along road segments and across junctions. Compared with PDE-informed  machine learning methods, it is computationally efficient and scales to large networks. 
The \textbf{contributions} of this paper are as follows.

\begin{enumerate}
\item A physics-informed learning method is proposed to estimate model parameters and predict how traffic changes over time on networks. 
\item The proposed SISneT model has the capability of modeling spatiotemporal dynamics of recurrent traffic congestion propagation over networks, in contrast to population level epidemiology models. 
\item The proposed framework is validated on traffic networks of increasing complexity: a highway segment with on- and off-ramps (NGSIM US-101) and an urban street grid (pNEUMA, Athens).
\end{enumerate}

The remainder of the paper is organized as follows.
Section~\ref{sec:lit} reviews related work on physics models and physics-informed models related to traffic.
Section~\ref{sec:meth} defines the traffic modeling problem and presents the SISneT formulation, the neural ODE framework, and its learning algorithm.
Section~\ref{sec:exp} presents the experiments.
Section~\ref{sec:conclu} concludes the study and discusses future work.

\section{Literature Review}
\label{sec:lit}

\noindent\textbf{SIS on networks.}
Traffic on networks is classically modeled by PDEs, such as the LWR conservation law~\cite{Lighthill-1955,Richards-1956,coclite2002trafficflowroadnetwork} and gas-kinetic models~\cite{HELBING2001183}. The PDE on each link must be coupled by boundary conditions at each junction, which are difficult to design, and solving the equation of every link is expensive on the city scale. 
In contrast, ODE models such as cell transmission model (CTM)~\cite{Daganzo-1994,DAGANZO199579} and ODE network model~\cite{herty2007ode} divide each link into cells of uniform density, and epidemic ODEs describe congestion spreading over a city~\cite{Saberi_2020}. 

Epidemic models such as SIR and SIS have been used to describe how traffic congestion spreads and dissipates in urban networks~\cite{wu2004simulation,Saberi_2020,learning_traffic_sis,chen_quasi_contagion}. Compared with SIR models, SIS models allow recovered roads to become congested again, which better matches recurrent daily traffic patterns while requiring only one state variable per unit. While most existing epidemic traffic studies track the fraction of congested roads on the city or cluster scale, networked SIS models~\cite{mei_epidemics_source,punzo_flow}  disaggregate compartment dynamics to individual links and nodes on a graph. 

\noindent\textbf{Physics-informed neural networks.}
Physics-informed neural networks (PINNs)~\cite{raissi2019pinn} fit data while penalizing the residual of a governing PDE. In transportation they mainly estimate traffic states on a single road, for example by learning the fundamental diagram jointly with a traffic flow model~\cite{shi2022pidl_fdl}, while PI-NeuGODE~\cite{mo2024pineugode} bakes physics into a graph neural ODE. 

There is another stream of studies that encode macroscopic fundamental diagram (MFD) into PINN.
Xue et al.~\cite{xue2024network} train a graph neural network to fill gaps in detector data by penalizing the difference between its predicted average flow and the flow implied by the MFD. Jiang et al.~\cite{jiang2026hybrid} use the MFD's flow--density relation to regularize a graph model for lane-level flow prediction. Roark et al.~\cite{roark2026learning} estimate the MFD itself with a multitask PINN whose loss encourages two parabolic branches to meet at the critical occupancy. Li et al.~\cite{li2024physics} use MFD similarity to determine how much each source region contributes when training a model for a target region. SIS-NODE instead models spatiotemporal propagation of traffic across individual links and nodes on a graph.


\section{Methodology}
\label{sec:meth}

\subsection{Problem Statement}
We represent the road network as a directed graph $G=(V,E)$, where $V=\{1,\ldots,N\}$ is the set of directed road segments and $E$ the set of admissible turning movements across intersections. Denote the system state at time $t$ as the normalized traffic density vector $\rho(t)=\{\rho_i(t)\}_{i=1}^{N}\in[0,1]^N$, where $\rho_i(t)=k_i(t)/k_i^{\max}$ is the vehicle density $k_i(t)$ on road $i$ normalized by its jam density $k_i^{\max}$. The change of road densities over time follows an ordinary differential equation (ODE):
\begin{equation}\label{eq:prob_ode}
    \rho(t) = \rho(t_0) + \int_{t_0}^{t} f\bigl(\rho(\tau), \tau\bigr)\,d\tau,
\end{equation}
where $f(\cdot)$ is the underlying traffic dynamics governed by physical parameters. Given initial states $\rho(t_0)$ and partial traffic observations, our goal is to learn a neural ODE surrogate $f_\theta$ parameterized by $\theta$ that minimizes the state prediction error:
\begin{equation}\label{eq:prob_obj}
\begin{aligned}
    \min_{\theta} \quad & \int_{t_0}^{t} \bigl\|\rho(\tau) - \hat{\rho}(\tau)\bigr\|^2 d\tau \\
    \text{s.t.} \quad & \hat{\rho}(t) = \rho(t_0) + \int_{t_0}^{t} f_\theta\bigl(\rho(\tau), \tau\bigr)\,d\tau.
\end{aligned}
\end{equation}

To solve this problem, we propose SIS-NODE (illustrated in Fig.~\ref{fig:model_pipeline}), which integrates SISneT into a graph neural ODE. 
In particular, SIS-NODE uses a fundamental diagram learner (FDL) to estimate traffic flux on each road. The predicted flux is then fed into a graph neural ODE for the density derivative computation and used for the SISneT-based loss computation.

\subsection{SIS Networked Transportation (SISneT) Model}
\label{sec:tsisnet}

\begin{figure}[!htb]
    \centering
    \includegraphics[width=\columnwidth]{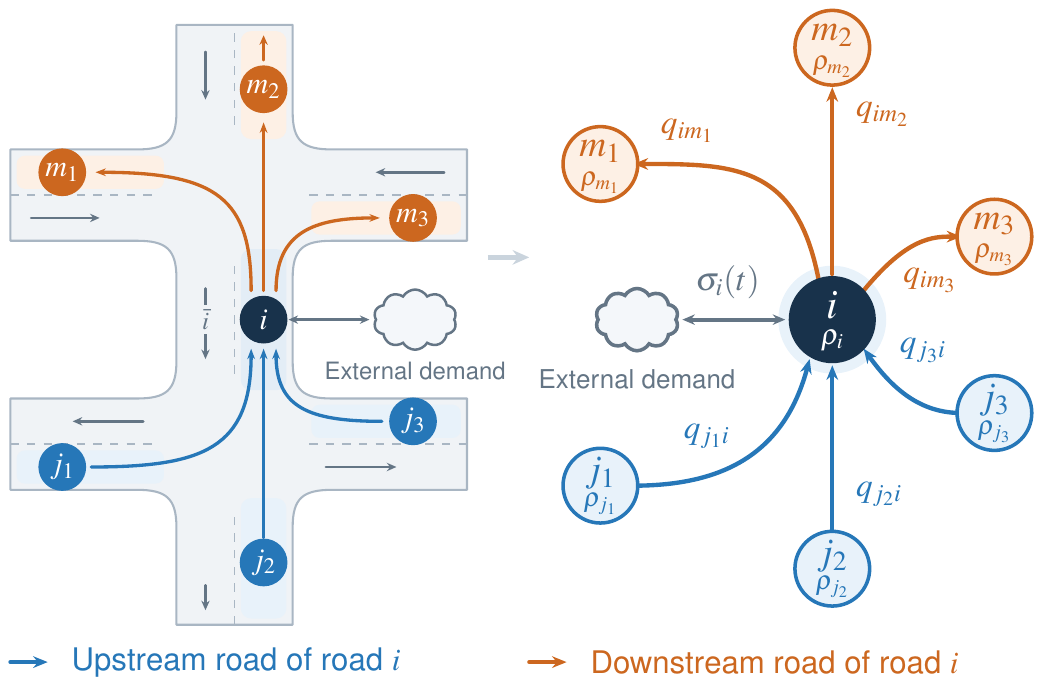}
    \caption{Physical roads (left) and their graph representation (right) in SISneT: $q_{ji}(t)=a_{ji}(t)q_j(t)(1-\rho_i(t))$ (blue for receiving and orange for sending) and net external exchange $\sigma_i(t)=\beta_i(t)(1-\rho_i(t))-\gamma_i(t)q_i(t)$ (gray cloud).}
    \label{RSIS_diagram}
\end{figure}

Inspired by SIS epidemic dynamics on networks~\cite{mei_epidemics_source}, the SIS Networked Transportation (SISneT) model characterizes the rate of change in normalized density $\rho_i(t)$ on each road $i$ through receiving flow minus sending flow:  
\begin{equation}\label{RSIR_flux}
\begin{split}
    \frac{d\rho_i(t)}{dt}
    &=\frac{1}{C_i}\Biggl[\underbrace{\bigl(1-\rho_i(t)\bigr)
      \left(\sum_{j=1}^{N}a_{ji}(t)q_j(t)+\beta_i(t)\right)}_{R_i(t)}\\
    &\quad -\underbrace{q_i(t)\left(\sum_{m=1}^{N}a_{im}(t)\bigl(1-\rho_m(t)\bigr)
                  +\gamma_i(t)\right)}_{S_i(t)}\Biggr],
\end{split}
\end{equation}
where $C_i=k_i^{\max}L_i$ is the vehicle storage capacity of road $i$ (with road length $L_i$). 
$1-\rho_i(t)$ is the fraction of available space on road $i$, and $q_i(t)$ is the traffic flux on road $i$. 

The first term $R_i(t)$ represents the receiving flow from upstream roads and external entries (where $a_{ji}(t)\in[0,1]$ is the turning ratio from road $j$ to $i$, and $\beta_i(t)\geq 0$ is the external demand inflow rate to road $i$), while the second term $S_i(t)$ represents the sending flow to downstream roads or leaves the network (where $\gamma_i(t)\in[0,1]$ is the external exit ratio satisfying $\sum_{m=1}^{N}a_{im}(t)+\gamma_i(t)=1$).

\subsection{Neural ODE Architecture}
\label{sec:neuralode}

For each road $i$ at time $t$, the input feature vector $x_i(t)$ consists of the current normalized traffic density $\rho_i(t)$, historical traffic conditions, road geometry, and observation indicators.

A shared encoder $E_\theta$ then maps these features to a latent representation $h_i(t)$, which the fundamental diagram learner (FDL) $H_\theta$ uses together with traffic density to predict traffic flux:
\begin{equation}\label{nn_flowhead}
    h_i(t)=E_\theta\bigl(x_i(t)\bigr), \qquad
    q_i(t)=H_\theta\bigl(h_i(t),\rho_i(t)\bigr).
\end{equation}

Unlike a conventional fundamental diagram that only takes traffic density into consideration, the FDL accounts for road characteristics and traffic context when predicting flux. The predicted traffic flux $q_i(t)$ is shared by the neural ODE vector field and the physics-informed training losses, linking the learned traffic dynamics to the flow conservation constraints.





To capture spatiotemporal propagation across the network, each road's latent representation and predicted traffic flux are concatenated into $[h_i(t),\,q_i(t)]$ and passed to a graph neural network (GNN). The GNN aggregates messages from upstream and downstream neighbors, and a decoder maps the aggregated node representations to the time derivative $\dot{\rho}_i(t)=f_{\theta,i}(h(t),q(t))$. Finally, a numerical ODE solver integrates $f_\theta$ forward in time to generate the predicted density trajectory $\hat{\rho}(t)$.

\subsection{Physics-Informed Training}
\label{sec:learning}

\begin{table*}[t]
  \centering
  \caption{\textbf{Traffic prediction on NGSIM and pNEUMA.}
    MAE and RMSE for density (dimensionless), count (vehicles), and sending flow (veh/s).
    Lower is better; bold marks the best available result before rounding.}
  \label{tab:traffic_comparison}
  \small
  \setlength{\tabcolsep}{3pt}
  \begin{tabular*}{\textwidth}{@{\extracolsep{\fill}}lcccccccccccc@{}}
    \toprule
    & \multicolumn{6}{c}{NGSIM} & \multicolumn{6}{c}{pNEUMA} \\
    \cmidrule(lr){2-7} \cmidrule(lr){8-13}
    & \multicolumn{2}{c}{Density} & \multicolumn{2}{c}{Count} & \multicolumn{2}{c}{Flow}
    & \multicolumn{2}{c}{Density} & \multicolumn{2}{c}{Count} & \multicolumn{2}{c}{Flow} \\
    \cmidrule(lr){2-3} \cmidrule(lr){4-5} \cmidrule(lr){6-7}
    \cmidrule(lr){8-9} \cmidrule(lr){10-11} \cmidrule(lr){12-13}
    Method
    & MAE$\downarrow$ & RMSE$\downarrow$ & MAE$\downarrow$ & RMSE$\downarrow$ & MAE$\downarrow$ & RMSE$\downarrow$
    & MAE$\downarrow$ & RMSE$\downarrow$ & MAE$\downarrow$ & RMSE$\downarrow$ & MAE$\downarrow$ & RMSE$\downarrow$ \\
    \midrule
    \multicolumn{13}{l}{\textit{Short-term prediction}} \\
    \addlinespace[2pt]
    SISneT & 0.0214 & 0.0275 & 1.053 & 1.336 & 0.294 & 0.378 & 0.0170 & \textbf{0.0283} & 0.565 & \textbf{0.887} & 0.131 & 0.227 \\
    CTM & 0.0229 & 0.0284 & 1.144 & 1.425 & 0.728 & 0.810 & 0.0436 & 0.0687 & 1.469 & 2.236 & 1.004 & 1.450 \\
    PINODE-SIS & 0.0248 & 0.0298 & 1.239 & 1.490 & 0.302 & 0.387 & 0.0165 & 0.0287 & 0.551 & 0.894 & 0.133 & 0.227 \\
    PINODE-CTM & 0.0247 & 0.0296 & 1.234 & 1.483 & 0.730 & 0.820 & 0.0168 & 0.0286 & 0.557 & 0.894 & 1.258 & 1.728 \\
    \midrule
    SIS-NODE (ours) & \textbf{0.0198} & \textbf{0.0246} & \textbf{0.990} & \textbf{1.234} & \textbf{0.259} & \textbf{0.346} & \textbf{0.0162} & 0.0285 & \textbf{0.545} & \textbf{0.887} & \textbf{0.104} & \textbf{0.211} \\
    \midrule
    \multicolumn{13}{l}{\textit{Long-term prediction}} \\
    \addlinespace[2pt]
    SISneT & 0.0911 & 0.1102 & 4.546 & 5.594 & 0.325 & 0.409 & 0.0829 & 0.1300 & 3.751 & 7.440 & \textbf{0.119} & 0.233 \\
    CTM & 0.0871 & 0.1020 & 4.367 & 5.166 & 0.629 & 0.724 & 0.0964 & 0.1445 & 4.617 & 8.184 & 0.306 & 0.655 \\
    PINODE-SIS & 0.0645 & 0.0874 & 3.196 & 4.327 & 0.380 & 0.492 & 0.0793 & 0.1065 & 2.980 & 4.632 & 0.172 & 0.245 \\
    PINODE-CTM & 0.0639 & 0.0854 & 3.170 & 4.236 & 0.782 & 0.918 & 0.0796 & 0.1088 & 3.056 & 4.855 & 1.981 & 2.305 \\
    \midrule
    SIS-NODE (ours) & \textbf{0.0351} & \textbf{0.0455} & \textbf{1.725} & \textbf{2.280} & \textbf{0.281} & \textbf{0.359} & \textbf{0.0688} & \textbf{0.0992} & \textbf{2.824} & \textbf{4.619} & 0.124 & \textbf{0.226} \\
    \bottomrule
  \end{tabular*}
\end{table*}


The training objective combines three losses: a density observation loss, a sending-flow loss, and a physics loss:
\begin{equation}\label{loss_phases}
    \mathcal{L}(\theta) = L_{\rho}(\theta) + \lambda_S L_S(\theta) + \lambda_{\mathrm{phys}} L_{\mathrm{phys}}(\theta),
\end{equation}
where $\lambda_S$ and $\lambda_{\mathrm{phys}}$ weight the flow and physics-informed losses, respectively.
We will detail each loss sequentially below.

\noindent\textbf{Density loss.}
The density loss measures the deviation between predicted and observed road densities over observed time steps $T_o$:
\begin{equation}
    L_{\rho}(\theta) = \frac{1}{|T_o|}\sum_{t\in T_o}\|\hat{\rho}(t)-\rho(t)\|^2.
\end{equation}
However, density observations alone cannot fully constrain the traffic flux, since different combinations of sending flow and downstream available space can produce the same density changes. Inspired by physics-informed deep learning (PIDL)~\cite{mo2024pineugode}, we introduce two additional losses to jointly train the FDL and the neural ODE vector field.

\noindent\textbf{Flow loss.}
Using the sending flow term $S_i(t)$ in \eqref{RSIR_flux}, the predicted traffic flux $q_i(t)$ leads to the predicted sending flow $\hat{S}_i(t)$, which is compared against observed $S_i(t)$: 
\begin{equation}\label{loss_obs}
    L_S(\theta) = \frac{1}{|T_o|}\sum_{t\in T_o}\bigl\|\hat{S}(t) - S(t)\bigr\|^2.
\end{equation}
This loss fits the FDL to measured sending flows while using the downstream available space to separate low traffic flux on road $i$ from downstream blockage.

\noindent\textbf{Physics loss.}
To keep the neural ODE consistent with flow conservation across the state space, we evaluate the SISneT equation $f_{\mathrm{phys}}(\rho(t),q(t))$ in \eqref{RSIR_flux} using the predicted traffic flux $q(t)$ on collocation states $T_c$, and penalize its difference from $f_\theta$:
\begin{equation}\label{loss_phys}
    L_{\mathrm{phys}}(\theta) = \frac{1}{|T_c|}\sum_{t\in T_c}\bigl\|f_{\theta}\bigl(h(t),q(t)\bigr) - f_{\mathrm{phys}}\bigl(\rho(t),q(t)\bigr)\bigr\|^2.
\end{equation}

 To stabilize training, we train SIS-NODE in three stages. Phase~I pretrains only the encoder and the FDL with $L_S(\theta)$ on observed states so that the predicted traffic flux $q_i(t)$ matches the actual traffic flux. Phase~II adds the GNN to minimize $L_S(\theta)+L_{\mathrm{phys}}(\theta)$ without ODE integration so that $f_\theta$ matches SISneT flow conservation. Phase~III then integrates $f_\theta$ through the ODE solver to jointly train all neural components under \eqref{loss_phases} across short and continuous trajectories.

\section{Experiments}
\label{sec:exp}

\begin{figure}[t]
    \centering
    \includegraphics[width=\columnwidth]{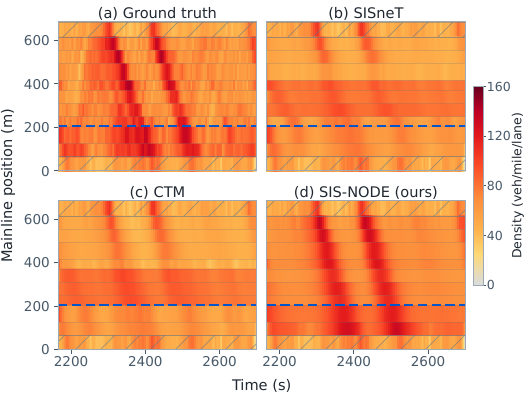}
    \caption{Panels show 5\,s mean density on mainline roads, with the vertical axis representing distance along the mainline. The dashed line marks the on-ramp merge at road 03.}
    \label{fig:ngsim_continuous}
    \vspace{-12pt}
\end{figure}

\subsection{Experiment Setup}

\noindent\textbf{Baseline methods.}
We compare five physical and physics-informed neural ODE methods across both networks:
\begin{enumerate}
    \item \textbf{SISneT}: The physical flow conservation ODE in \eqref{RSIR_flux}. Its  fundamental diagram is calibrated, while coefficients are computed from vehicle trajectories.
    \item \textbf{CTM}: The cell transmission model~\cite{Daganzo-1994,DAGANZO199579}. Its free-flow speed $v_f$ and capacity $Q$ are fixed from recorded dataset maxima ($w=5$\,m/s), with coefficients computed from trajectories.
    \item \textbf{PINODE-SIS}: A PI-NeuGODE~\cite{mo2024pineugode} baseline. Its GNN ODE weights are trained on observed densities and trajectory rollouts from the frozen SISneT model.
    \item \textbf{PINODE-CTM}: Same architecture and training setup as PINODE-SIS, but uses CTM for physics supervision.
    \item \textbf{SIS-NODE (ours)}: Our physics-informed graph neural ODE. Its neural weights are trained jointly via \eqref{loss_phases} using observed densities, sending flows, and routing, inflow, and exit coefficients computed based on trajectory.
\end{enumerate}


\begin{figure*}[t]
    \centering
    \includegraphics[width=\textwidth]{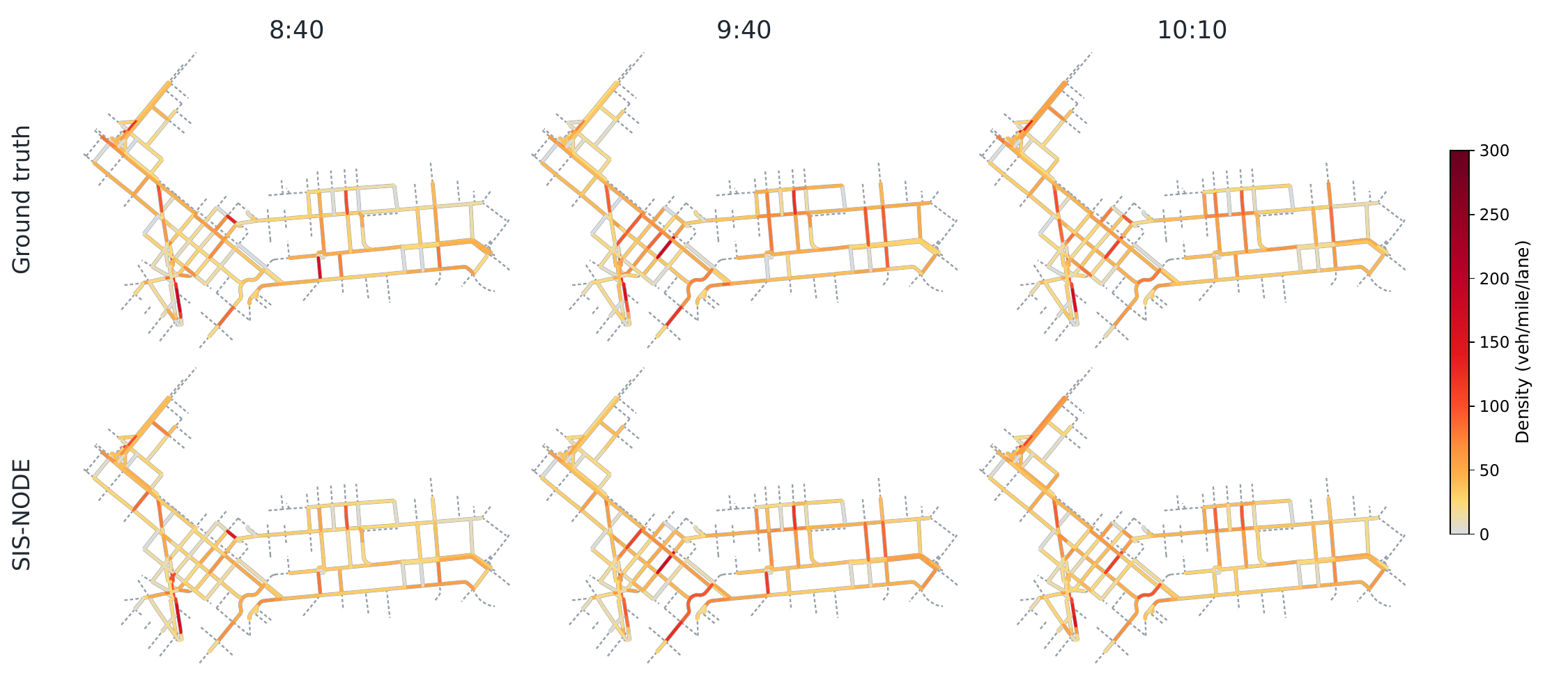}
    \caption{\textbf{Spatial traffic density on the pNEUMA urban network (Nov.~1, 2018).} Ground truth (top) and SIS-NODE (bottom) at 08:40, 09:40, and 10:10. Colored links represent 153 interior states; dashed gray links denote 79 boundary states identified by open directed road endpoints. Opposing directions are slightly offset for visibility.}
    \label{fig:pneuma_comparison}
    \vspace{-12pt}
\end{figure*}

\noindent\textbf{Evaluation metrics.}
We report MAE and RMSE averaged across all interior roads for normalized density, vehicle counts, and sending flow. 

\noindent\textbf{Prediction tasks.}
We evaluate two tasks. \textit{Short-term prediction} forecasts the next 5\,s window from start times sampled every 30\,s along each test trajectory, using the current observed density and past 10\,s mean density as initial inputs. \textit{Long-term prediction} initializes the model only once at the start of each test trajectory and integrates the ODE continuously to the end without resetting interior road states; boundary densities are fixed to observations. Both tasks evaluate 5\,s averages on scored interior roads. The two tasks evaluate 12 metrics per dataset. 

\noindent\textbf{Datasets.}
Experiments will be conducted on two benchmark datasets:
\begin{enumerate}
    \item \textbf{NGSIM}: Vehicle trajectories recorded on a 640\,m southbound stretch of US-101 in Los Angeles, California, with five lanes on mainline, an on-ramp, and an off-ramp, during a 45-minute morning peak period (07:50--08:35, June~15, 2005)~\cite{fhwa2016ngsim}. 
    \item \textbf{pNEUMA}: Urban vehicle trajectories recorded by drones over a $1.3\,\text{km}^2$ central district in Athens, Greece, during morning peak hours across four days (Oct.~24, 29, 30, and Nov.~1, 2018)~\cite{barmpounakis2020pneuma}. 
\end{enumerate}

\subsection{NGSIM}
{\csname @clubpenalty\endcsname=0\clubpenalty=0\widowpenalty=0\brokenpenalty=0
The US-101 highway graph contains 11 mainline cells and one on-ramp. Observed densities at the upstream boundary, off-ramp junction, downstream boundary, and on-ramp cells are prescribed throughout both tasks, leaving the remaining eight interior roads for evaluation. Training, development, and test intervals span 1590, 525, and 535\,s. Both tasks use prescribed boundary densities, with common initial states, targets, and masks across methods.

Table~\ref{tab:traffic_comparison} shows that SIS-NODE achieves the lowest error across all 12 short- and long-term metrics on NGSIM. SIS-NODE reduces long-term density RMSE by 46.7\% relative to the strongest baseline (0.0455 vs.\ 0.0854 for PINODE-CTM) and flow RMSE by 12.2\% (0.359 vs.\ 0.409\,veh/s for SISneT). This shows that combining the FDL with SISneT flow conservation prevents errors from building up over long rollouts across the highway merge. Figure~\ref{fig:ngsim_continuous} illustrates the continuous spatiotemporal density rollout over the test horizon. In the ground truth (Fig.~\ref{fig:ngsim_continuous}a), two prominent congestion waves originate near the downstream boundary around $t=2300$\,s and $2420$\,s and propagate upstream across the on-ramp merge (dashed line). Whereas SISneT and CTM (Fig.~\ref{fig:ngsim_continuous}b--c) quickly diffuse these waves in the middle segments and underestimate the resulting queue buildup, SIS-NODE (Fig.~\ref{fig:ngsim_continuous}d) accurately captures the upstream propagation speed, wave timing, and peak congestion intensity across the merge zone.\par}

\subsection{pNEUMA}
{\csname @clubpenalty\endcsname=0\clubpenalty=0\widowpenalty=0\brokenpenalty=0
The urban network contains 232 directed roads (153 scored), with 12 segments for model training and computing coefficients, 6 development segments (Oct.~24, 29, and 30, 2018), and 6 test segments (Oct.~30 and Nov.~1). Both tasks use prescribed boundary densities, with common initial states, targets, and masks across methods.

Table~\ref{tab:traffic_comparison} shows that SIS-NODE achieves the lowest error on 9 of the 12 pNEUMA metrics. Figure~\ref{fig:pneuma_comparison} compares ground truth and SIS-NODE density at 08:40, 09:40, and 10:10 on Nov.~1, 2018. From 08:40 to 10:10, traffic builds up from a few busy roads to the central street grid and main corridors. SIS-NODE matches this change over time and predicts the peak of the density well on the main congested roads, while keeping low density on surrounding streets. However, compared with the ground truth, our method still tends to smooth the peak density across connected roads and underestimates the highest density values on the most congested links.\par}

\begin{table}[t]
  \centering
  \caption{\textbf{Long-term TEST density errors.}
    $L_S$: sending flow loss; $L_{\mathrm{phys}}$: physics-informed loss.
    Lower is better; best results are bold.}
  \label{tab:loss_ablation}
  \small
  \setlength{\tabcolsep}{3pt}
  \begin{tabular*}{\columnwidth}{@{\extracolsep{\fill}}lcccc@{}}
    \toprule
    & \multicolumn{2}{c}{NGSIM} & \multicolumn{2}{c}{pNEUMA} \\
    \cmidrule(lr){2-3} \cmidrule(lr){4-5}
    Variant & MAE$\downarrow$ & RMSE$\downarrow$ & MAE$\downarrow$ & RMSE$\downarrow$ \\
    \midrule
    w/o $L_S$ & 0.0464 & 0.0602 & 0.0716 & 0.1018 \\
    w/o $L_{\mathrm{phys}}$ & 0.0402 & 0.0515 & 0.0758 & 0.1017 \\
    w/o both & 0.0663 & 0.0934 & 0.0762 & 0.1037 \\
    \midrule
    SIS-NODE (full)
    & \textbf{0.0351} & \textbf{0.0455} & \textbf{0.0688} & \textbf{0.0992} \\
    \bottomrule
  \end{tabular*}
\end{table}

\subsection{Ablation Study: Contribution of the Loss Terms}
\label{sec:loss_ablation}
{\csname @clubpenalty\endcsname=0\clubpenalty=0\widowpenalty=0\brokenpenalty=0
We evaluate the role of the physical constraints in~\eqref{loss_phases} by comparing the full SIS-NODE model against variants trained without sending flow supervision (w/o $L_S$), without physics consistency (w/o $L_{\mathrm{phys}}$), and with density supervision alone (w/o both) under identical architectures and training budgets.

As shown in Table~\ref{tab:loss_ablation}, removing either loss degrades long-term rollout accuracy across both networks, and removing both causes the sharpest drop (particularly on NGSIM, where density RMSE more than doubles). Training with $L_{\rho}$ alone does not uniquely determine the traffic flow $q_i(t)$: because road flux in~\eqref{RSIR_flux} multiplies $q_i(t)$ by downstream available space $1-\rho_m(t)$, an unsupervised fundamental diagram learner can output inaccurate traffic flows that the GNN compensates for during training, hurting test generalization. The flow loss $L_S$ resolves this issue by fitting $q_i(t)$ through the measured sending flows, while $L_{\mathrm{phys}}$ keeps the learned derivative $f_\theta$ close to SISneT vehicle balance across the state space, reducing accumulated error over long rollouts.\par}


\section{Conclusions}
\label{sec:conclu}

This paper introduced SIS-NODE, a physics-informed graph neural ODE framework that unifies networked epidemic dynamics and continuous-time deep learning for spatiotemporal traffic propagation. 
Extensive evaluations on real world vehicle trajectories demonstrate the effectiveness of this synthesis across distinct network topologies. On the NGSIM US-101 highway corridor, SIS-NODE achieves the best performance across all 12 evaluation metrics and reduces long-term density RMSE by 46.7\% over the strongest baseline. On the pNEUMA urban street grid, SIS-NODE leads on 9 of 12 metrics (including every long-term density and vehicle count measure), and ablation studies confirm that sending flow supervision and physics-informed regularization act synergistically to stabilize long-term rollouts.

We plan to extend our learning-based framework, SIS-NODE, to citywide road networks for real-time congestion forecasting and active traffic management. We will also study how road connectivity shapes the spread and dissipation of congestion across the network based on our model.

\section*{Acknowledgment}
\ifivreview\else
The authors thank Prof. Qiang Du and Dr. Madison Ihrig for their helpful recommendations on SISneT. This work was supported by NSF CPS-2038984, ERC-2133516.
\fi
Generative AI tools were used to assist with graph drafting and language polishing of this manuscript; the authors have thoroughly checked and verified the entire paper and take full responsibility for its content.

\bibliographystyle{ditect}
\bibliography{refs/ref,refs/ref_Di}
\end{document}